\documentclass{article}

\PassOptionsToPackage{numbers, compress}{natbib}

\usepackage[dblblindworkshop, final]{neurips_2026}
\workshoptitle{2nd Workshop on Advances in Representation Learning for Earth Observation}

\usepackage[utf8]{inputenc}
\usepackage[T1]{fontenc}
\usepackage{hyperref}
\usepackage{url}
\usepackage{booktabs}
\usepackage{amsfonts}
\usepackage{nicefrac}
\usepackage{microtype}
\usepackage{graphicx}
\usepackage{amsmath}
\usepackage{caption}
\usepackage{multirow}
\usepackage[table]{xcolor}   
\hypersetup{pdftitle={Evaluation of a Cross-Domain SSL-Pretrained Point-Cloud Encoder on Aerial LiDAR},
  pdfauthor={Nischal Singh}}
\title{Evaluation of a Cross-Domain SSL-Pretrained\\Point-Cloud Encoder on Aerial LiDAR}

\author{%
  Nischal Singh \\
  SatSure Analytics India Pvt.\ Ltd. \\
  Bengaluru, India \\
  \texttt{nischal.singh38@gmail.com} \\
}

\begin{document}
\maketitle

\begin{abstract}
Each point-cloud domain still gets its own model, trained from scratch on its own labels.
Point-cloud self-supervision has followed scaling \emph{within}
domains rather than across them.
Utonia is a step towards one encoder for all point clouds, pretrained jointly over five
domains; remote sensing is one of them, but as aerial \emph{photogrammetry}: no aerial LiDAR is in its pretraining mixture, and neither benchmark used here appears in it.
Is a domain-specific encoder
still necessary? Keeping Utonia's 137\,M-parameter Point Transformer~v3 \emph{frozen} and training
only a linear probe, decoder probe, or LoRA, we measure how well it segments
two large-scale aerial LiDAR (ALS) benchmarks from different countries and sensors,
DALES and FRACTAL, and what that saves in labels. On FRACTAL
we reach \textbf{0.807 mIoU / 0.963 OA} on the full official test split using
\textbf{3.6\,\% of the training area}, exceeding the published fully-supervised
RandLA-Net baseline (0.772 mIoU/ 0.961 OA); on DALES, with the full training area, we match
KPConv's published mIoU (0.815 vs 0.811). 
\end{abstract}

\section{Introduction}
Aerial laser scanning now maps whole countries, for terrain and forest
inventories~\cite{forestinv} and for drainage and flood modelling~\cite{lidarflood}. Open
archives already hold $1.8\times10^{11}$ points~\cite{alspretrain}. Labels do not
follow: annotation is manual, or automatic and then manually corrected and
audited~\cite{dales,fractal}, so labelling cost scales with the area surveyed. ALS is
demanding in its own right: nadir sensing, low and
anisotropic density (14--80\,pts/m\textsuperscript{2} here), and a heavily skewed class
distribution. What matters is how much can be done with few labels and the many
unlabelled points already in hand, which is precisely what self-supervision is for.

Point-cloud self-supervision followed a lineage of its own: masked modelling
on CAD objects~\cite{pointbert,pointmae}, then contrastive and masked objectives on
scenes~\cite{pointcontrast,msc}. Frozen features stayed weak, collapsing onto low-level
spatial cues rather than semantics, the \emph{geometric shortcut} Sonata~\cite{sonata}
named and suppressed, which is what made probing meaningful; Concerto~\cite{concerto} added a
2D--3D joint embedding. Self-supervision on ALS itself is
newer and far less explored: contrastive pretraining with hard-negative
filtering recovers 94\,\% of full-label performance from a tenth of the ISPRS
labels~\cite{havana}, and masked autoencoding over a continental US corpus beats training
from scratch on every downstream ALS task~\cite{alspretrain}. Both pretrain \emph{on} ALS, and
every encoder here is pretrained \emph{within} a single domain, so a new sensing modality
is still expected to earn a corpus and an encoder of its own, and the labels to train
them.

\textbf{Utonia}~\cite{utonia} drops that expectation, training a \emph{single}
Point Transformer~v3~\cite{ptv3} jointly across five domains: remote sensing, outdoor
LiDAR, indoor RGB-D, object CAD and video-lifted clouds. Two of its choices matter here. \emph{Causal modality blinding} randomises
which channels are visible in pretraining, so a colourless input is a case the
encoder was trained for, not an out-of-distribution one, and no separate
colour-free model is needed; this matters because
ALS colour is inconsistent across datasets. \emph{Perceptual granularity rescale} makes
the spatial unit an explicit knob, which is what porting to a new sensing geometry
requires. Its
remote-sensing domain is photogrammetry rather than LiDAR: Hong Kong's 3D map,
6{,}136 of 250{,}434 pretraining samples. \emph{No aerial LiDAR is in Utonia's pretraining
mixture.}

We therefore ask \emph{what a single encoder pretrained across domains, and never updated,
already knows about ALS, and what that saves in labels.} The experiment was performed on \textbf{DALES} and \textbf{FRACTAL}, sharing
no country, sensor or class definition, so encoder properties separate from dataset
properties. We report training-area curves that quantify the amount of training data required to match or surpass published baselines, 
a class-wise account of what each variant (linear probe, decoder probe, LoRA) recovers, and a visualization of 
the raw features from the encoder through PCA.

\section{Setup}
\textbf{Datasets.} \textbf{DALES}~\cite{dales}: 40 Canadian $500\times500$\,m scenes,
official 29/11 split, 8 classes (\texttt{Unknown} ignored), \emph{no colour}: RGB identically zero, so we put LAS return structure in those three unused bands (return number, number of
returns, and first-to-last position, each scaled to $[0,1]$). It pays only
once the encoder is adapted: $+0.007$ mIoU under LoRA fine-tuning against $-0.004$ under
the frozen decoder probe. \textbf{FRACTAL}~\cite{fractal}: IGN's national Lidar~HD benchmark,
250\,km\textsuperscript{2} in 100{,}000 $50\times50$\,m patches, 7 classes,
orthophoto RGB (NIR also ships, unused here), $27\times$ DALES by training area, and
skewed to rare classes, which mIoU weights equally.

\textbf{Variants.} The encoder is Utonia's 137\,M PTv3~\cite{utonia}, prior work by
others; ours is the ALS transfer and the study. What sits on top matters~\cite{geofm}, so
we run three variants, two probing the \emph{frozen} encoder and one fine-tuning it: a
\textbf{linear probe},
\texttt{Linear}(1386,\,$C$), 9.7\,k / 11.1\,k parameters (FRACTAL / DALES) on the five-stage fusion; a
\textbf{decoder probe}, a from-scratch PTv3 decoder (20.5\,M); and \textbf{LoRA fine-tuning}, that
decoder plus \emph{new} rank-16 adapters~\cite{lora} (515\,k) beside the encoder's attention
\texttt{qkv}. To be explicit: \emph{fine-tuning} here trains new adapter
parameters, and no pretrained weight is updated in any variant. Trainable parameters reach 13.3\,\%, dominated by the decoder.

\textbf{Protocol.} The encoder takes \textbf{nine bands}: $xyz$, RGB, normals. Both
are tiled to 50\,m with tile-local XY and absolute $Z$; normals come from PCA over the 16
nearest neighbours, oriented upward, Utonia's point-to-sensor convention, since ALS
looks down. Training areas are matched \textbf{in
km\textsuperscript{2}}, not tiles: one FRACTAL patch is one tile, one DALES scene
100. Utonia's granularity rescale multiplies coordinates by 0.05 before a 0.01\,m grid sample: an effective voxel of \textbf{0.20\,m}, $1.39\times$ mean point spacing on DALES
(48\,pts/m\textsuperscript{2}) and $1.13\times$ on FRACTAL (32), at train and test alike.
Every run trains \textbf{8 epochs} at batch 8. Subsets are prefixes of \emph{one} seeded permutation, hence nested.
Scoring is point-wise on the \textbf{full official test splits} (11 DALES scenes; all
10{,}000 FRACTAL patches); a fixed \textbf{2{,}000-patch} FRACTAL subsample is used where
faster scoring is needed, and every result states whether it uses them. Optimiser, schedule, augmentation and other hyperparameters are in App.~\ref{app:setup}.

\section{Results}
\begin{table}[!t]\centering\small
\caption{Results against published baselines on each benchmark, all scored on the full
official test splits (11 DALES scenes; all 10{,}000 FRACTAL patches).
$\dagger$~Retrained by those authors under one
shared protocol; on FRACTAL their RandLA-Net scores 0.706 against IGN's published 0.772,
so these are that pipeline's numbers rather than the benchmark's canonical ones.
$\S$~With LAS return structure in the unused colour
channels; without it, 0.808.}\label{tab:main}
\setlength{\tabcolsep}{4.5pt}
\begin{tabular}{lllrrcc}
\toprule
& Method & Source & Labelled area (km\textsuperscript{2}) & \% of train & mIoU & OA \\
\midrule
\multirow{2}{*}{}
DALES   & KPConv                       & \cite{dales}                & 7.25  & 100\,\% & 0.811 & \textbf{0.978} \\
        & PTv3 from scratch            & \cite{spatial}$^\dagger$    & 7.25  & 100\,\% & 0.797 & 0.972 \\
        \rowcolor{gray!14}
        & Frozen Utonia + \textbf{LoRA}$^\S$ & \textbf{this work}    & 7.25  & 100\,\% & \textbf{0.815} & 0.977 \\
        \rowcolor{gray!14}
        & Frozen Utonia + \textbf{decoder}   & \textbf{this work}    & 7.25  & 100\,\% & 0.787 & 0.975 \\
        \rowcolor{gray!14}
        & Frozen Utonia + \textbf{linear}    & \textbf{this work}    & 7.25  & 100\,\% & 0.716 & 0.966 \\
        \rowcolor{gray!14}
        & Frozen Utonia + \textbf{LoRA}      & \textbf{this work}    & 0.50  & \phantom{0}7\,\% & 0.696 & 0.960 \\
\midrule
FRACTAL & RandLA-Net                   & \cite{ignrandlanet}         & 200.0 & 100\,\% & 0.772 & 0.961 \\
        & KPConv (retrained)           & \cite{spatial}$^\dagger$    & 200.0 & 100\,\% & 0.798 & 0.960 \\
        & PTv3 from scratch            & \cite{spatial}$^\dagger$    & 200.0 & 100\,\% & \textbf{0.841} & \textbf{0.964} \\
        \rowcolor{gray!14}
        & Frozen Utonia + \textbf{LoRA}      & \textbf{this work}    & 7.25  & \textbf{3.6\,\%} & 0.807 & 0.963 \\
        \rowcolor{gray!14}
        & Frozen Utonia + \textbf{decoder}   & \textbf{this work}    & 7.25  & 3.6\,\% & 0.742 & 0.958 \\
        \rowcolor{gray!14}
        & Frozen Utonia + \textbf{linear}    & \textbf{this work}    & 7.25  & 3.6\,\% & 0.682 & 0.945 \\
        \rowcolor{gray!14}
        & Frozen Utonia + \textbf{LoRA}      & \textbf{this work}    & 3.75  & \textbf{1.9\,\%} & 0.780 & 0.961 \\
\bottomrule
\end{tabular}
\end{table}

\textbf{The representation transfers, and it is label-efficient.} We exceed the dataset's official published baseline on
FRACTAL and match KPConv's published mIoU on DALES (Table~\ref{tab:main}). A PTv3 trained from scratch on all
200\,km\textsuperscript{2} reaches 0.841 mIoU~\cite{spatial}; the same architecture,
pretrained across domains and left frozen, trained on
7.25\,km\textsuperscript{2}, reaches 0.807 at near-identical OA (0.963 vs 0.964), within 0.034 mIoU on one twenty-seventh of the labels. Halving the training data to
\textbf{3.75\,km\textsuperscript{2} (1.9\,\%)} still exceeds the official baseline on mIoU
(0.780) at equal OA (0.961). On DALES, training on two of the 29 scenes
(0.5\,km\textsuperscript{2}) already beats every supervised network benchmarked in the
DALES paper except KPConv, all of which were trained from scratch on the full 29
(Table~\ref{tab:main}).

\begin{figure}[!b]\centering
\includegraphics[width=0.90\textwidth]{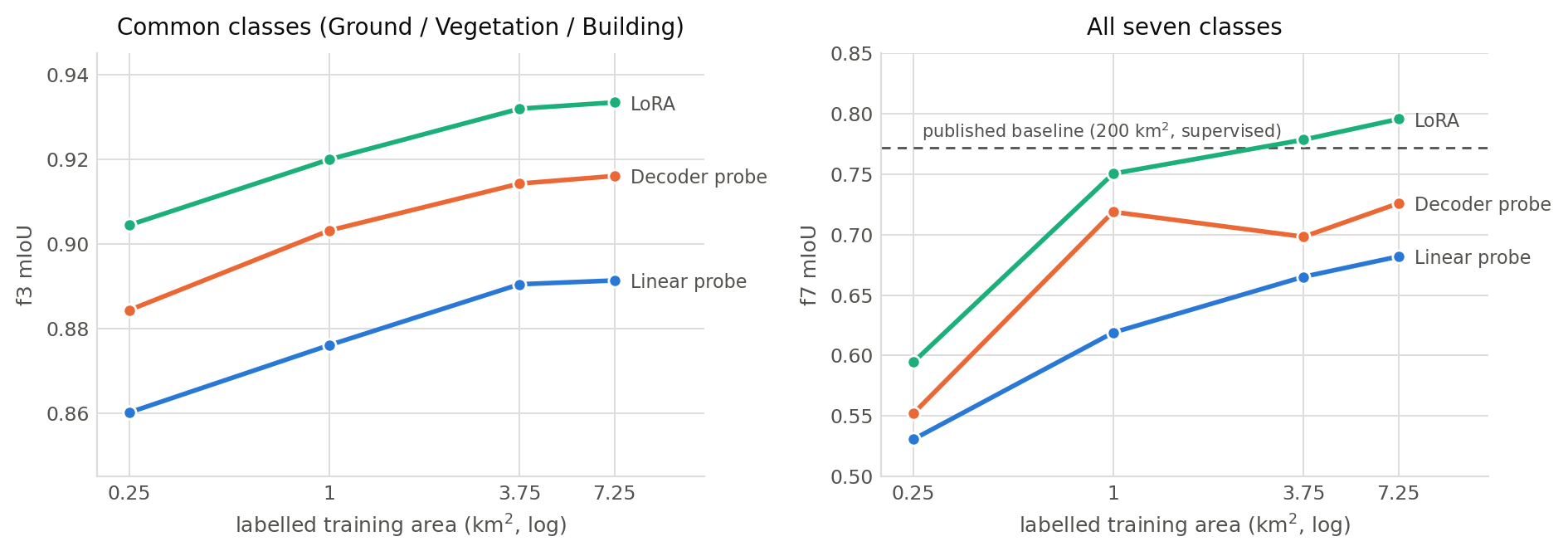}
\caption{Data-efficiency curves on \textbf{FRACTAL}, three variants across four labelled areas.
\textbf{Left:} the three common classes, near-saturated at the smallest labelled area.
\textbf{Right:} all seven, where the rare classes still climb; LoRA crosses the official
baseline between 1.00 and 3.75\,km\textsuperscript{2}. The decoder probe is
\emph{non-monotone} at 3.75\,km\textsuperscript{2} and LoRA is not, which we do not read as
evidence that LoRA removes the rare-class swings. All twelve points use the 2{,}000-patch
subsample; Table~\ref{tab:main} is full-split.}\label{fig:scaling}
\end{figure}

\textbf{Additional data buys rare classes, not common ones.} On \textbf{FRACTAL}, over a
$29\times$ increase in labelled area (0.25\,$\rightarrow$\,7.25\,km\textsuperscript{2},
subsample-scored; Figure~\ref{fig:scaling}) the decoder probe
gains $+0.012$ IoU on Ground and $+0.006$ on Vegetation against $+0.499$ on Bridge and
$+0.324$ on Permanent~structure; the mean over Ground,
Vegetation and Building (98.9\,\% of labelled points) moves
$0.884\rightarrow0.916$ and saturates by 3.75\,km\textsuperscript{2}.
The rare-class errors are semantic neighbours, not noise: they go to the most similar or
adjacent class, e.g.\ Truck$\rightarrow$Cars (28.7\,\%) and Fences$\rightarrow$Vegetation
(19.4\,\%) on DALES, Bridge$\rightarrow$Ground on FRACTAL (App.~\ref{app:confusion}).

\begin{table}[t]\centering\small
\caption{Class-wise transferability on the three classes both benchmarks share, each at
its full labelled area. ``Frozen'' is the linear probe (9.7--11.1\,k trainable parameters). Both benchmarks are scored on their full official test
splits, so every $\Delta$ is like-for-like. Buildings take the largest gain on both; the
relative order of the other two classes differs between the datasets.}\label{tab:transfer}
\begin{tabular}{lccc@{\hspace{7pt}}ccc}
\toprule
& \multicolumn{3}{c}{DALES} & \multicolumn{3}{c}{FRACTAL} \\
Class & frozen & LoRA & $\Delta$ & frozen & LoRA & $\Delta$ \\
\midrule
Vegetation & 0.906 & 0.932 & $+0.026$ & 0.916 & 0.941 & $+0.024$ \\
Ground     & 0.960 & 0.969 & $+0.009$ & 0.892 & 0.922 & $+0.031$ \\
Building   & 0.942 & 0.972 & $+0.030$ & 0.859 & 0.935 & $+0.077$ \\
\bottomrule
\end{tabular}
\end{table}

\textbf{Class-wise, LoRA fine-tuning buys buildings; the rest is dataset-specific.} The three
shared classes separate what the frozen representation solves from what LoRA fine-tuning adds
(Table~\ref{tab:transfer}, both on their full official test splits). Buildings gain
most on both ($+0.030$, $+0.077$). On FRACTAL they lead the next class by $0.046$; on
DALES only by $0.004$, where every class already starts at or above $0.906$ frozen and there is
little left to gain. Vegetation and ground then swap places, so we claim no
dataset-independent \emph{ordering}. What reproduces is that scattered multi-return canopy, the geometry least like the encoder's pretraining sources, is already captured frozen, while large planar regions at varying height are what LoRA fine-tuning buys.

\begin{figure}[t]\centering
\includegraphics[width=\textwidth]{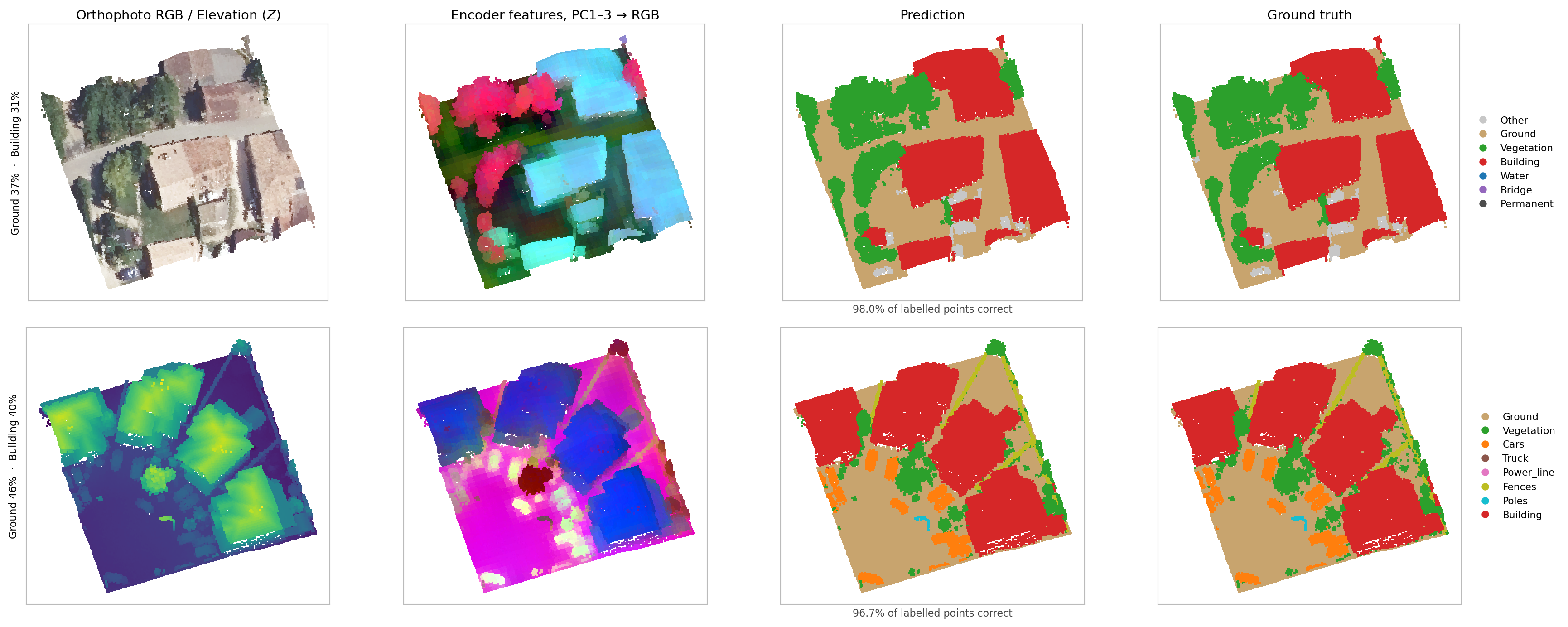}
\caption{Frozen-encoder features contain class structure on both benchmarks. One slightly tilted test patch each. Left: orthophoto RGB for FRACTAL; elevation for DALES, which ships \emph{no}
colour at all. Then \textbf{frozen features projected to PC1--3}; the best
model's prediction; and ground truth (label sets differ, so each row carries its own
legend). On FRACTAL, roofs and ground are a similar beige-grey yet separate cleanly in
PC1--3, so the encoder is not simply reading colour; on DALES, PC1--3 separates building, vegetation and cars. Contrast is
stretched per patch (App.~\ref{app:pca}).}\label{fig:panels}
\end{figure}

\textbf{What the features hold.} We run PCA directly on the 1{,}386-dim feature vector
the Utonia encoder emits, and the classes separate visibly in
the result (Figure~\ref{fig:panels}).

\section{Limitations}
On DALES we call the result a match and not a win. Depending on input channels, our
LoRA mIoU is 0.808 (without returns) or 0.815 (with); KPConv's 0.811 lies between the
two, and our best result exceeds it by only 0.004. Every run uses a single
seed.

The largest FRACTAL training data we used is 3.6\,\% of its training set.
The behaviour of the curve closer to full supervision is yet to be explored.

LoRA fine-tuning was still needed rather than linear or decoder probing alone, and
our comparison with the baselines is not matched in capacity. Utonia's PTv3 encoder has
137\,M parameters, against about 15\,M for KPConv~\cite{kpconv}, 1.2\,M for
RandLA-Net~\cite{randlanet} and 46\,M for a standard PTv3~\cite{ptv3}; even the decoder we
train on the frozen encoder (20.5\,M) is $1.4\times$ KPConv. Part of what the probes
achieve may therefore come from trainable capacity rather than from the pretrained
representation. Separating the two needs capacity-matched controls, such as the same
probes on a randomly initialised frozen encoder, across seeds and training schedules,
which we leave to future work. The backbone is also heavy, with throughput far below
superpoint methods~\cite{spt,ezsp}.

\section{Conclusion}
An encoder that never saw aerial LiDAR worked well on both segmentation benchmarks.
A PCA of its raw features already separates the classes. We attribute this structure to
Utonia's joint cross-domain pretraining, though how much of the result it explains, rather
than the capacity trained on top, remains to be separated. On DALES it emerges from
geometry alone, as that dataset ships no colour: the geometry-first representation Utonia
argues for~\cite{utonia}, in a sensing modality absent from its pretraining. Training only added parameters
matches KPConv's mIoU on DALES, using all of that dataset's labelled area, and
exceeds RandLA-Net's on FRACTAL from just 3.6\,\% of its training area.

Left frozen, the encoder falls short of both baselines, so
the headline numbers still rest on LoRA fine-tuning. What is missing is concentrated in
the rare classes, and these are the classes where more labelled area still pays. 
These experiments suggest that a cross-domain encoder is a viable starting point when little or
no ALS pretraining corpus exists, with a small adaptation and labels aimed at the rare
classes.

\newpage
\newpage
\appendix
\section*{Appendix}

\section{Experimental setup}\label{app:setup}
All experiments use \textbf{Pointcept} (\url{https://github.com/Pointcept/Pointcept}) on
one workstation with 2$\times$NVIDIA L40S (46\,GB each); every run is single-GPU, the two
cards running independent jobs rather than data-parallel. The released Utonia checkpoint
holds encoder weights only (137{,}253{,}114 parameters), so every decoder is trained from
scratch. Table~\ref{tab:app_hparams} gives the training settings.

\begin{table}[h]\centering\small
\caption{Training hyperparameters. Identical across the three variants except for the
last two rows.}\label{tab:app_hparams}
\begin{tabular}{ll}
\toprule
Setting & Value \\
\midrule
Epochs / batch size        & 8 / 8 \\
Optimiser                  & AdamW, weight decay 0.005 \\
Loss                       & cross-entropy $+$ Lov\'asz-softmax, equal weight \\
Schedule                   & \texttt{OneCycleLR}, cosine, 4\,\% warm-up \\
Learning rate, from scratch & $4\times10^{-3}$ (decoder, head) \\
Learning rate, in encoder  & $4\times10^{-4}$ (LoRA adapters) \\
Budget equalisation        & per-budget repeat factor, $\sim$1{,}000 steps/epoch \\
\midrule
Augmentation               & $z$-rotation, flip $p{=}0.5$, jitter $\sigma{=}0.005$, \\
                           & scale $\pm10\,\%$, \texttt{GridSample}, crop to 65{,}536 pts \\
\midrule
Linear probe               & \texttt{Linear}(1386,\,$C$), 9.7\,k / 11.1\,k (FRACTAL / DALES) \\
Decoder probe              & PTv3 decoder from scratch, 20.5\,M \\
LoRA                       & decoder $+$ rank-16 adapters ($\alpha{=}32$, dropout 0.1) \\
                           & on encoder attention \texttt{qkv}, 515\,k \\
\bottomrule
\end{tabular}
\end{table}

\section{Per-class results}\label{app:results}
\begin{table}[h]\centering\footnotesize
\caption{Table~\ref{tab:main} broken out per class, same runs and same full official test
splits. Shaded rows are \textbf{this work}, the variant named in bold, the Utonia
encoder~\cite{utonia} frozen throughout. The retrained PTv3 and KPConv baselines are absent
because that work reports only aggregates~\cite{spatial}. IGN's published per-class values
average to 0.775 against the 0.772 mIoU it reports; both are quoted as published.
$\S$~this run puts LAS return structure in DALES' unused colour channels.}\label{tab:app_classwise}
\setlength{\tabcolsep}{3pt}
\begin{tabular}{lrr@{\hspace{6pt}}cccccccc@{\hspace{6pt}}cc}
\toprule
Method & km\textsuperscript{2} & \% & Grnd & Veg & Cars & Truck & Pow.l. & Fence & Poles & Bldg & mIoU & OA \\
\midrule
\multicolumn{13}{l}{\textbf{DALES}, 8 classes, official 11-scene test split} \\
KPConv (published)~\cite{dales} & 7.25 & 100 & 0.971 & 0.941 & 0.853 & 0.419 & 0.955 & 0.635 & 0.750 & 0.966 & 0.811 & \textbf{0.978} \\
\rowcolor{gray!14}
Frozen Utonia + \textbf{LoRA}$^\S$ & 7.25 & 100 & 0.969 & 0.932 & 0.847 & 0.442 & 0.954 & 0.638 & 0.767 & 0.972 & \textbf{0.815} & 0.977 \\
\rowcolor{gray!14}
Frozen Utonia + \textbf{decoder} & 7.25 & 100 & 0.968 & 0.927 & 0.830 & 0.350 & 0.943 & 0.601 & 0.716 & 0.963 & 0.787 & 0.975 \\
\rowcolor{gray!14}
Frozen Utonia + \textbf{linear} & 7.25 & 100 & 0.960 & 0.906 & 0.655 & 0.184 & 0.928 & 0.498 & 0.656 & 0.942 & 0.716 & 0.966 \\
\rowcolor{gray!14}
Frozen Utonia + \textbf{LoRA} & 0.50 & \phantom{0}7 & 0.951 & 0.888 & 0.764 & 0.102 & 0.899 & 0.439 & 0.580 & 0.944 & 0.696 & 0.960 \\
\midrule
\multicolumn{13}{l}{\textbf{FRACTAL}, 7 classes, all 10{,}000 official test patches} \\
& & & Grnd & Veg & Bldg & Watr & Brdg & Perm & Othr & & & \\
RandLA-Net (published)~\cite{ignrandlanet} & 200.0 & 100 & 0.919 & 0.938 & 0.904 & 0.901 & 0.652 & 0.635 & 0.475 & & 0.772 & 0.961 \\
\rowcolor{gray!14}
Frozen Utonia + \textbf{LoRA} & 7.25 & \textbf{3.6} & 0.922 & 0.941 & 0.936 & 0.887 & 0.785 & 0.632 & 0.546 & & \textbf{0.807} & \textbf{0.963} \\
\rowcolor{gray!14}
Frozen Utonia + \textbf{LoRA} & 3.75 & \textbf{1.9} & 0.921 & 0.939 & 0.925 & 0.871 & 0.740 & 0.641 & 0.419 & & 0.780 & 0.961 \\
\rowcolor{gray!14}
Frozen Utonia + \textbf{decoder} & 7.25 & 3.6 & 0.916 & 0.935 & 0.893 & 0.869 & 0.563 & 0.564 & 0.452 & & 0.742 & 0.958 \\
\rowcolor{gray!14}
Frozen Utonia + \textbf{linear} & 7.25 & 3.6 & 0.892 & 0.917 & 0.859 & 0.794 & 0.450 & 0.553 & 0.312 & & 0.682 & 0.945 \\
\bottomrule
\end{tabular}
\end{table}

\noindent
Two readings the aggregates hide. On DALES the variants separate almost entirely on small
objects: from linear probe to LoRA, Ground moves $0.960\rightarrow0.969$ and Building
$0.942\rightarrow0.972$, against Truck $0.184\rightarrow0.442$ and Cars
$0.655\rightarrow0.847$. Truck is the weakest class throughout, falling to 0.102 at two
scenes, which hold only 12\,k training Truck points (1.7\,\% of the 749\,k in all 29). The baselines for the two-scene
comparison in Section~3 are the DALES paper's six supervised networks, all trained on all
29 scenes: KPConv (0.811), PointNet++ (0.683), ConvPoint (0.674), SuperPoint Graph
(0.606), PointCNN (0.584), ShellNet (0.574)~\cite{dales}; our two-scene LoRA run reaches
0.696.

\section{Class confusion}\label{app:confusion}

\begin{figure}[h]\centering
\includegraphics[width=\textwidth]{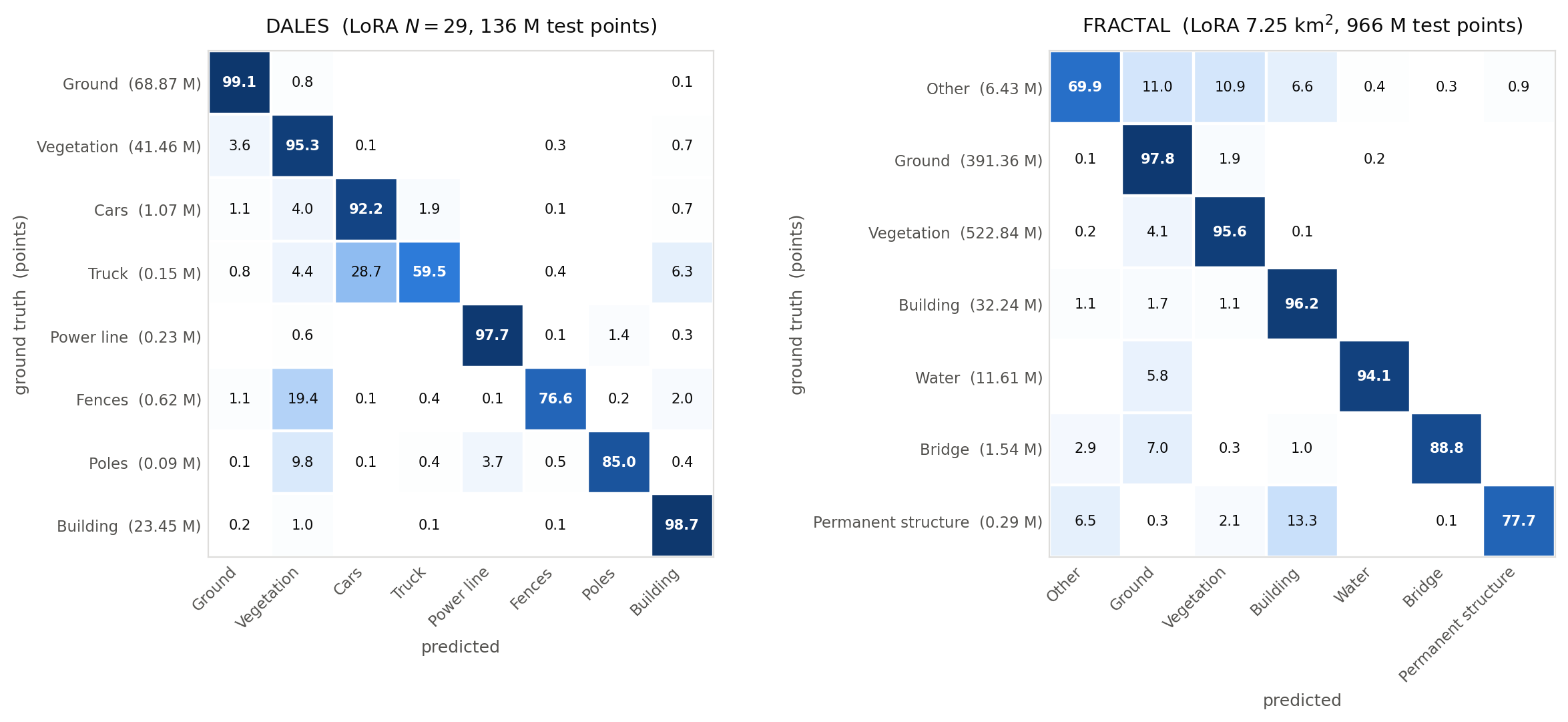}
\caption{Confusion over every labelled point of each full test split, from the saved
per-tile predictions of the best model on each benchmark. Rows are normalised ground
truth, so each row sums to 100 and the diagonal is recall; cells below 0.05\,\% are blank,
and row labels carry class support. Both matrices reproduce their run's own logged
per-class IoU and accuracy to $4\times10^{-5}$, which is what establishes correct tile
pairing: a mis-paired matrix still looks plausible.}\label{fig:confusion}
\end{figure}

\noindent
\textbf{The errors are semantic neighbours, not noise.} On DALES the dominant confusion is
\textbf{Truck$\rightarrow$Cars} (28.7\,\% of truck points), also our weakest class
(IoU 0.442): the two differ by size rather than shape or context, and Truck has 154\,k
test points against Cars' 1.07\,M. Next are \textbf{Fences$\rightarrow$Vegetation} (19.4\,\%)
and \textbf{Poles$\rightarrow$Vegetation} (9.8\,\%), thin vertical structure absorbed into
the canopy beside it. Poles also leak 3.7\,\% into Power~line, the one confusion between
two thin classes rather than into a bulk one.

\textbf{On FRACTAL the rare classes lose on both sides at once.} Permanent~structure
recalls 0.777 at precision 0.772 (IoU 0.632) and Bridge 0.888 at 0.871 (IoU 0.785):
neither is simply missed nor simply over-predicted, the errors being close to symmetric.
Their destinations are the informative part --- Permanent~structure to \textbf{Building}
(13.3\,\%) and \texttt{Other} (6.5\,\%), Bridge to \textbf{Ground} (7.0\,\%), Water's only
real error 5.8\,\% into Ground at the shoreline --- each the bulk class that physically
abuts it. \texttt{Other} behaves as the catch-all it is, 0.699 recall spread evenly over
Ground (11.0\,\%) and Vegetation (10.9\,\%). This is the disaggregation behind the
rare-class behaviour in Section~3: a rare class is not failing in isolation, it is being
traded against the common class it touches.

\section{Encoder feature visualisation}\label{app:pca}
Features are the 1{,}386-dim five-stage fusion taken straight from the frozen encoder with
no probe attached, averaged over fragment views, centred, and projected onto their top
three PCA eigenvectors, mapped to RGB by a 1st--99th percentile stretch. 

\begin{figure}[p]\centering
\includegraphics[width=0.86\textwidth]{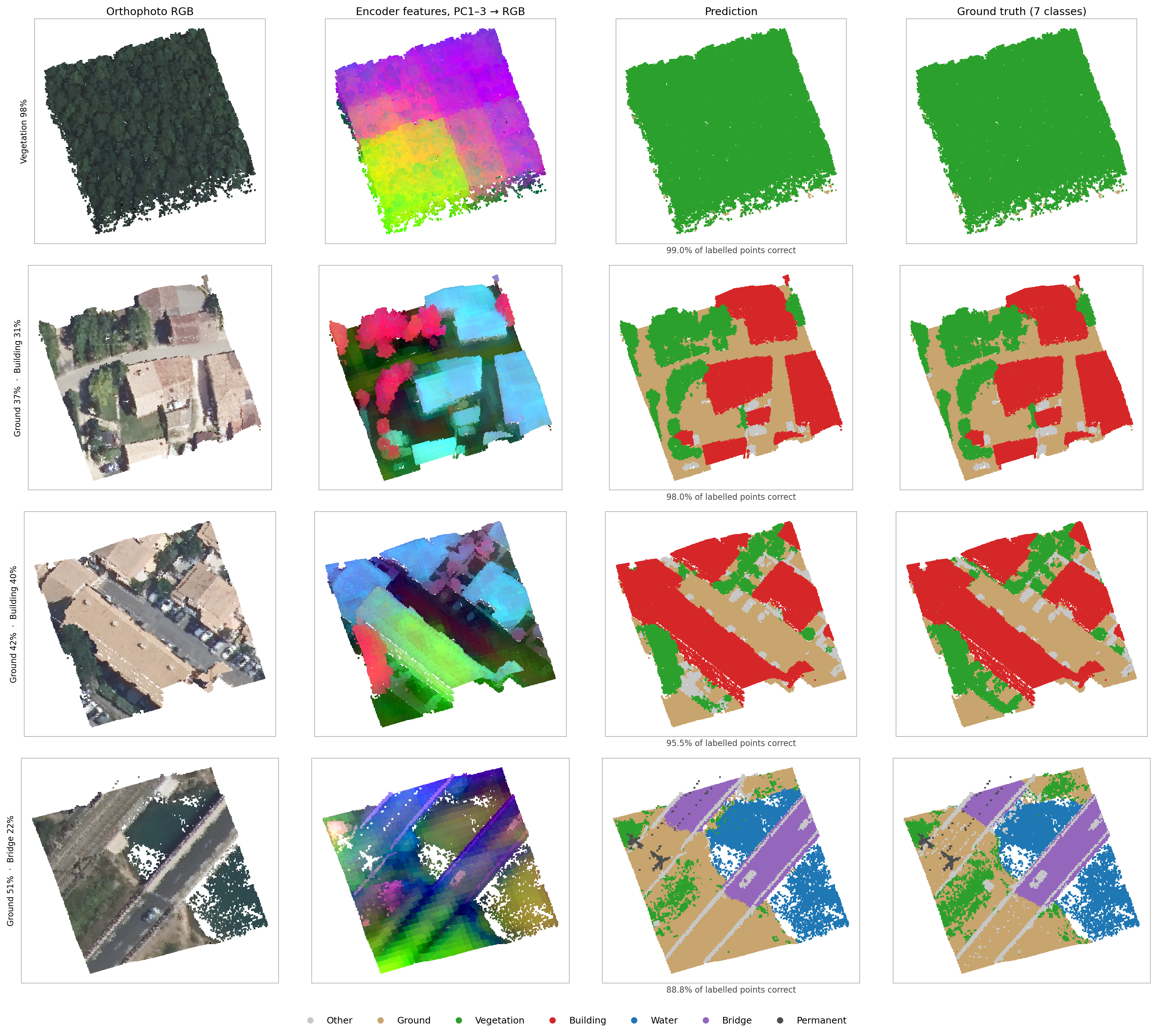}
\caption{Four FRACTAL test patches at a slight tilt, one shared PCA basis. IGN orthophoto
RGB; frozen encoder features projected to PC1--3, no labels used; the prediction of the
headline LoRA run (7.25\,km\textsuperscript{2}); ground truth. Row labels give the two
largest classes; per-patch accuracy spans 88.8--99.0\,\%, so these are representative
rather than uniformly easy.}
\label{fig:galfractal}
\end{figure}

\begin{figure}[p]\centering
\includegraphics[width=0.86\textwidth]{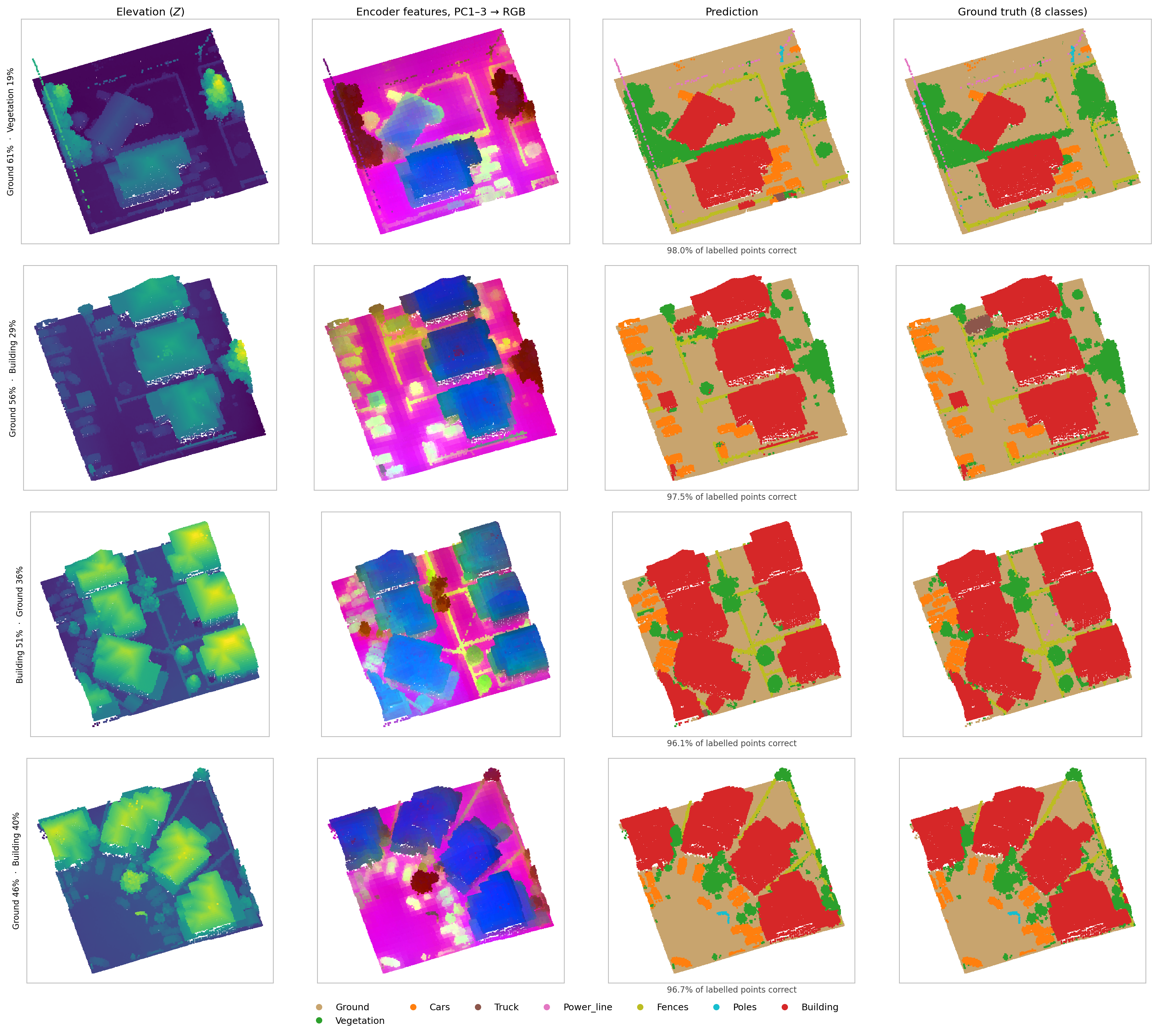}
\caption{Four DALES test tiles at a slight tilt, one shared PCA basis. Elevation, standing
in for the colour DALES does not have; frozen encoder features projected to PC1--3, no
labels used; the prediction of the headline LoRA run ($N{=}29$, with returns); ground
truth. Elevation cannot separate objects at the same height (canopy from roof, car from
ground); PC1--3 does, on every tile. The second row shows a failure the aggregate hides:
the truck (brown in ground truth) is absorbed into Building, 883 of its 940 points --- tile
Truck IoU 0.024, on a tile still 97.5\,\% correct overall.}
\label{fig:dales}
\end{figure}

\end{document}